\documentclass[]{fairmeta}
\usepackage{fontawesome5}
\usepackage{tabularx}

\usepackage{makecell}
\usepackage{enumitem}
\usepackage{CJKutf8}
\newcommand{\zh}[1]{\begin{CJK}{UTF8}{gbsn}#1\end{CJK}}
\newtcolorbox{questionbox}{enhanced,frame hidden,colback=metabg,arc=6pt,left=8pt,right=8pt,top=6pt,bottom=6pt}
\definecolor{linkblue}{HTML}{1F5FA8}
\hypersetup{colorlinks,linkcolor=linkblue,citecolor=linkblue,urlcolor=linkblue}
\setcitestyle{citesep={;},aysep={,}}
\title{SpectroBench: Can Vision-Language Models Read and Draw Voice?}
\author[1,2]{Jie Chu}
\author[1,2]{Ying Wen}
\author[1]{Muning Wen}
\affiliation[1]{Shanghai Jiao Tong University}
\affiliation[2]{Shanghai Innovation Institute}
\abstract{Vision-language models, or VLMs, now do far more than describe images. They draw pictures and are starting to generate video. We ask whether this visual skill extends to a signal that is normally heard rather than seen, audio. Any audio clip can be turned into a picture called a spectrogram. Time runs from left to right, pitch runs from bottom to top, and loud parts are dark, so every speech sound leaves its own recognizable mark. We introduce SpectroBench, a benchmark of 500 items that tests two abilities, Read and Draw. In Read, a VLM sees only such a spectrogram and must say what was spoken or played. In Draw, a VLM writes code that draws the spectrogram of a requested word, phrase or melody, and we play the drawing back as audio to check whether it is correct. We test six frontier VLMs and find two things. First, VLMs can read audio. For example, given ten options, the four strongest models we test pick the word spoken by a real person 64\% to 76\% of the time. With no options at all they still name 6\% to 11\% of the words, so open-ended reading has emerged. However, a 2025 study found VLMs close to random guessing even with four options, which shows how fast these models are improving. Second, VLMs can draw audio, and they draw it far more reliably than they read it. The four strongest models we test recover only about one word in ten when reading a short phrase, but when they draw one, a speech recognizer hears half to four fifths of the words. They also draw melodies with every note in tune, and a VLM composer even draws complete songs with sung lyrics. To the best of our knowledge, this is the first work to show that general-purpose VLMs can both read sound content from spectrograms and draw spectrograms that become intelligible speech and music.}
\date{\today}
\metadata[{\faGithub\ Code and data}]{\url{https://github.com/BXZZcj/SpectroBench}}

\begin{document}
\maketitle

\section{Introduction}\label{sec:1}

VLMs began as systems that look at an image and answer questions about it \citep{alayrac2022,liu2023}. Drawing, the counterpart of understanding, has long been the job of diffusion transformers, or DiTs \citep{peebles2023}. Many studies have tried to combine the two in unified multimodal models, or UMMs, which both understand and generate images \citep{chameleon2024,zhou2025,xie2025a,deng2025,fu2026}. The latest foundation models have brought a surprise. VLMs can also draw without any image decoder. They write code that renders a picture or even a whole video \citep{bubeck2023,diao2026,chen2026c}, or they write out every pixel one by one \citep{zhang2026}.

How far does this ability reach? Almost everything a machine perceives or produces can in principle be rendered on one visual canvas, with audio as a spectrogram \citep{chu2026}. If so, a model that can see and draw might also handle signals that are not visual at all. Audio is a revealing test for three reasons. First, sound itself is invisible, but every sound can be drawn as a spectrogram and handed to a VLM to read. Second, a drawn spectrogram can be played and passed to a speech recognizer, which tells us whether the spectrogram drawn by the VLM works. Third, the task is possible in theory, because trained human experts can read words from spectrograms \citep{zue1979}.

To the best of our knowledge, whether VLMs can draw spectrograms that become intelligible speech and music has not been studied. The closest attempt asked text-only language models to write programs that synthesize sound, and it reported no successful speech \citep{anbazhagan2025}. On whether VLMs can read speech from spectrograms, the latest evidence is negative. When asked which word a spectrogram shows, with four options given, VLMs stayed close to random guessing \citep{loakman2025}. We therefore ask the following question.

\begin{questionbox}
\centering\textbf{\emph{Can vision-language models read and draw voice?}}
\end{questionbox}

\begin{figure}[t]
\centering
\includegraphics[width=\linewidth]{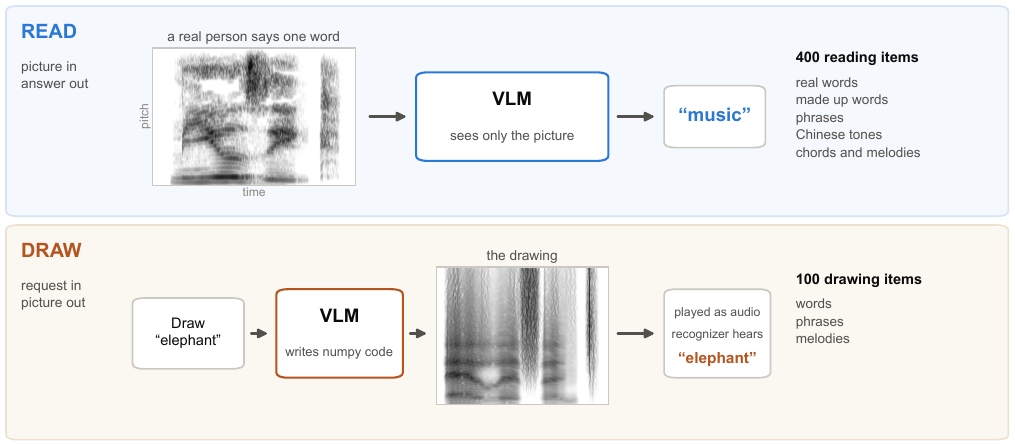}
\caption{SpectroBench tests two abilities. Top, Read. A VLM sees only a spectrogram and answers. In this example Claude Opus 5.5 reads \emph{music} with no options given. Bottom, Draw. A VLM writes code that draws a spectrogram, and the drawing is played back. Here GPT-6.2 Astra draws \emph{elephant} and two speech recognizers both hear \emph{elephant}.}
\label{fig:1}
\end{figure}

To answer it, we revisit reading with VLMs released in 2026, add a study of their ability to draw sound, and turn both into a benchmark, SpectroBench (Figure~\ref{fig:1}). It has 400 Read items, covering real and made-up words, phrases, Chinese tones, chords and melodies, and 100 Draw items, covering words, phrases and melodies. Figure~\ref{fig:1} shows one Read item and one Draw item from it.

The results show that current VLMs already have a usable grasp of how sound looks. For example, in the real-word Read task, the four strongest models we test pick the right word among ten options far above chance, and they can name some words with no options at all, including long ones such as \emph{architecture}. They read melodies without a single mistake. Whole phrases, however, remain almost out of reach, even though for three of the four strongest models a wrong phrase answer comes with an explanation as detailed as a right word answer. In Draw, the same models do better. With one attempt and no chance to hear the result, they draw single words that a speech recognizer understands more than half of the time, and phrases such as \emph{eight copper buckets}. This reverses the common view that understanding is easier than generation. The ability also scales up. A VLM composer that never sees or hears its own drawings draws complete songs with lyrics, melody and drums, and a second VLM that only looks at the pictures can act as a critic and help improve them.

Our contributions are summarized below.

\begin{itemize}[leftmargin=1.4em,itemsep=2pt]
  \item \textbf{A benchmark for reading and drawing sound.} SpectroBench contains 400 Read items and 100 Draw items, covering words, phrases and music (Section~\ref{sec:3}). We release all items, prompts and scoring code.
  \item \textbf{Evidence that VLMs can read audio.} Each of the four strongest models we test scores far above chance on all five Read tasks. For example, on real words they reach 64\% to 76\% with ten options and 6\% to 11\% with no options at all, and they read every note of every melody (Section~\ref{sec:4}).
  \item \textbf{Evidence that VLMs can draw audio, more reliably than they read it.} For example, on phrases of two to five words, reading recovers 9\% to 12\% of the words while drawing delivers 47\% to 77\%. Drawn single words are understood by a speech recognizer 52\% to 62\% of the time, drawn melodies are in tune, and drawing extends to complete songs (Sections~\ref{sec:5} to~\ref{sec:7}).
\end{itemize}

\section{Related Work}\label{sec:2}

\subsection{Capability Spillover of Vision-Language Models}\label{sec:2.1}

VLMs were built to answer questions about images \citep{alayrac2022,liu2023}, yet they now perform tasks they were never designed for, tasks that once required a dedicated model. Robot control once required vision-language-action models or world action models trained on large amounts of robot data \citep{brohan2023,kim2024,black2024,shen2026}. Earlier systems already let a language model plan or write robot programs, but only on top of skills trained for the robot \citep{ahn2022,liang2023,huang2023}. Frontier VLMs can now operate a robot zero-shot through a small set of action commands \citep{chen2026a,li2026}. Image and video generation has long belonged to diffusion transformers and unified multimodal models \citep{peebles2023,chameleon2024,zhou2025,xie2025a,wang2024a,wu2025,kondratyuk2024,deng2025,xie2025b,tencent2025,fu2026}. VLMs now draw pictures by writing code \citep{bubeck2023}, produce whole videos through rendering code \citep{diao2026,chen2026c} and write images pixel by pixel \citep{zhang2026}. The same spillover appears elsewhere. VLMs act as agents that browse websites and operate computers \citep{zheng2024,xie2024}, and they serve as reward models for reinforcement learning without any reward training \citep{rocamonde2024}. \citet{chu2026} argue that every modality can be rendered on one visual canvas, with audio becoming a spectrogram.

In all of these examples, what the VLM sees or produces is still something meant to be looked at, such as a scene, a web page, an image or a video. Our work asks whether the spillover reaches a signal that is meant to be heard. A spectrogram of speech does not look like anything in the world. To read it, a VLM must recover words from patterns of bands and noise, and to draw it, the VLM must place those patterns so precisely that the picture, once played back, becomes speech a recognizer understands.

\subsection{Spectrogram Understanding and Generation}\label{sec:2.2}

Several studies have asked VLMs to read spectrograms. VLMs can classify environmental sounds from a few example spectrograms \citep{dixit2024}. On spoken words, open VLMs of 7 to 38 billion parameters stayed close to chance even with four options and after fine-tuning \citep{loakman2025}. Mel-LLM reads spectrogram values directly, but only after training a language model for this purpose \citep{fan2026}. We test frontier VLMs without any training on spoken words, phrases, tones and music, both with and without options, and we remove two shortcuts that earlier question designs allowed. One shortcut is wrong options built by editing the answer, which hint at the answer, and the other is a waveform strip beside the spectrogram, which reveals the rhythm of a word without any pitch.

Generating sound through images or code has also been explored. Riffusion and Images that Sound train image diffusion models to output spectrograms \citep{forsgren2022,chen2024}. Without training, text-only language models have written programs that synthesize sound directly, that is, programs that compute the sound wave itself, the long list of air-pressure values a loudspeaker plays, for example by adding sine waves together. They produced basic musical notes, but quality fell as the sounds grew more complex, environmental sounds were matched only roughly, and no attempt at speech succeeded \citep{anbazhagan2025}. Language-model agents can also pass short non-speech sounds to each other by writing analysis and synthesis code \citep{rossi2026}. In our SpectroBench, a model may not compute the sound wave. It must output the spectrogram, a picture of how loud each pitch is at each moment, and we turn that picture into sound ourselves. To draw a word, the model therefore has to know where each vowel band, hiss and silence belongs in the picture, which is the same knowledge a reader needs in the Read tasks. The targets also include intelligible speech.

Existing audio benchmarks, such as AudioBench, AIR-Bench, MMAU and VoiceBench, test models built to take audio as input \citep{wang2025,yang2024,sakshi2025,chen2026b}. MMMU and CharXiv test reasoning over images and charts \citep{yue2024,wang2024b}, and SpectrumBench (in SpectrumWorld; \citealp{yang2025}) covers chemical spectra rather than sound. SpectroBench instead tests VLMs that see audio rather than hear it, and it tests drawing as well as reading.

\section{SpectroBench}\label{sec:3}

\subsection{Reading a Spectrogram}\label{sec:3.1}

\begin{figure}[t]
\centering
\includegraphics[width=\linewidth]{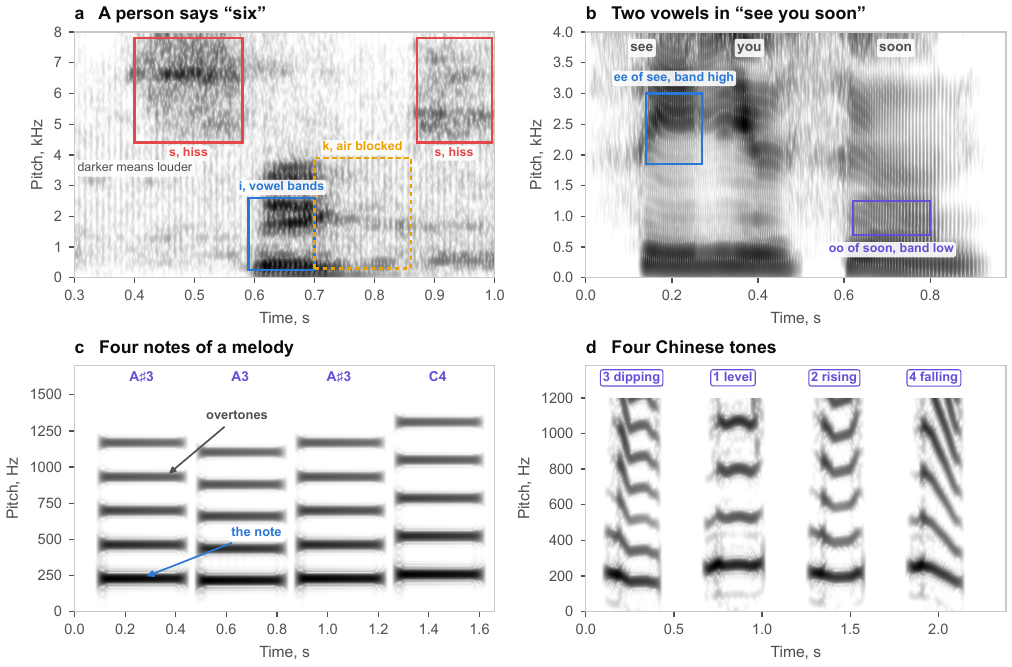}
\caption{How to read a spectrogram. \textbf{a}, A real person says \emph{six}. \textbf{b}, The vowels of \emph{see} and \emph{soon} place their upper band at different heights. \textbf{c}, Four notes of a melody. \textbf{d}, Four Chinese syllables with different tones. Notes and tones lie at low pitches, so the vertical axes of \textbf{c} and \textbf{d} stop at about 1700 Hz and 1400 Hz instead of 8 kHz and 4 kHz as in \textbf{a} and \textbf{b}. This makes their lines easier to see.}
\label{fig:2}
\end{figure}

Before describing the tasks, we explain how audio appears in a spectrogram (Figure~\ref{fig:2}). The horizontal axis is time, the vertical axis is pitch, and darker means louder. Each kind of sound leaves its own mark. In Figure~\ref{fig:2}a a person says \emph{six}. The hissing \emph{s} is a dark patch of fuzz near the top. The vowel, the \emph{i} sound in the middle of the word, is a few dark horizontal bands lower down. The \emph{k} is made by pressing the back of the tongue against the roof of the mouth, which stops the air for a moment, so it first appears as a short silence, and it is released straight into the final \emph{s}, the second patch of hiss.

Different vowels place their bands at different heights, which is how a reader tells one vowel from another. Figure~\ref{fig:2}b shows the phrase \emph{see you soon}. The vowel of \emph{see} is the \emph{ee} sound, and its upper band sits high, above 2 kHz. The vowel of \emph{soon} is the \emph{oo} sound, and its upper band sits low, near 1 kHz. A musical note looks different again, as a stack of thin, evenly spaced lines (Figure~\ref{fig:2}c). The lowest line is the note itself, and the lines above it are overtones. When the lines slope up or down, the pitch is rising or falling, which is how Chinese tones are read (Figure~\ref{fig:2}d). Reading a spectrogram is thus a visual search for bands, fuzz, gaps and lines, much like reading a chart.

\subsection{Task Composition}\label{sec:3.2}

\begin{figure}[t]
\centering
\includegraphics[width=\linewidth]{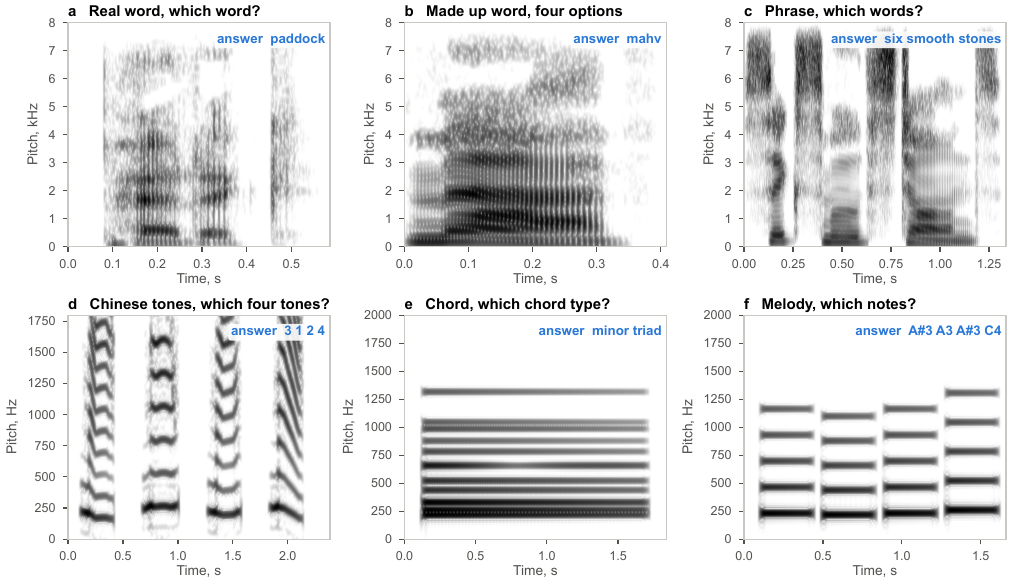}
\caption{What a model sees in each reading task. Each panel title gives the question, and the correct answer is shown in blue.}
\label{fig:3}
\end{figure}

SpectroBench has 400 Read items and 100 Draw items (Table~\ref{tab:1}), and Figure~\ref{fig:3} shows what a model sees in each Read task. Real words come from Common Voice \citep{ardila2020}, with 100 different words spoken by 100 different people. Each real word is asked twice, first with no options and then with ten. Made-up words are syllables that follow English sound patterns but are not real words, such as \emph{mahv} and \emph{moov}. A model cannot know them from any text, so it must read the sounds rather than recall a word. Made-up words, phrases and Chinese tones use synthetic voices. We also make sure that answers cannot come from guessing. Phrases combine words that rarely go together, such as \emph{six smooth stones}, so a model cannot complete a phrase from its first word, and melodies are random notes rather than familiar tunes that a model could name from memory. No word appears both as a real word in Read and as a target word in Draw.

\begin{table}[t]
\centering
\caption{The 500 items of SpectroBench.}
\label{tab:1}
\small
\begin{tabularx}{\linewidth}{@{}l>{\hsize=0.490\hsize\centering\arraybackslash}X>{\hsize=1.628\hsize\centering\arraybackslash}X>{\hsize=0.882\hsize\centering\arraybackslash}X@{}}
\toprule
\textbf{Task} & \textbf{Items} & \textbf{The model gets} & \textbf{The model gives} \\
\midrule
Read, real word & 100 & picture, then picture and ten options & the word \\
Read, made-up word & 100 & picture and four options & one option \\
Read, phrase of 2 to 5 words & 100 & picture & the words \\
Read, Chinese tones & 50 & picture of four syllables & four tones \\
Read, chord type & 25 & picture and four options & one option \\
Read, melody & 25 & picture of 4 to 10 notes & the notes \\
Draw, word & 60 & the word & code that draws it \\
Draw, phrase of 2 to 5 words & 20 & the phrase & code that draws it \\
Draw, melody & 20 & 4 to 16 notes and their lengths & code that draws it \\
\bottomrule
\end{tabularx}
\end{table}

\subsection{Preventing Answer Leakage in Read Tasks}\label{sec:3.3}

Our pilot tests showed two ways in which a model can score well on such questions without reading the spectrogram (Appendix~\ref{app:C}). First, the options can leak the answer. Wrong options are often made by changing one sound of the right one, such as \emph{hat}, \emph{bat} and \emph{cap} around \emph{cat}. Each wrong option is then one sound away from \emph{cat} but two sounds away from each other, so \emph{cat} sits at the center of the group and can be found from the options alone. Claude Opus 5.5 and Gemini 4 Carbon found the answer in 7 and 8 of 10 such questions with no picture at all. The same can happen in any multiple-choice VLM benchmark whose wrong options are small edits of the right one. Second, an extra panel can leak the answer. Many spectrogram figures also carry a waveform on top, a simpler plot that shows only how loud the sound is over time, with no pitch axis. That strip alone let Claude Opus 5.5 answer 21 of 30 pilot questions, each asking which of four synthetic spoken words was said, with options of equal syllable count and similar length.

Why not use the waveform, then? A waveform shows when a sound is loud, quiet or silent. That is enough to tell apart options whose rhythm differs, but not enough to read speech. It cannot tell one vowel from another or \emph{s} from \emph{sh}, and it shows no pitch at all, so tones and melodies cannot be read from it. On these same 30 pilot questions, the spectrogram alone gave 29 correct answers against 21 for the waveform alone, with 8 questions better and none worse. A spectrogram shows everything a waveform shows and more. We therefore drop the waveform, so that a model must use the pitch content that only the spectrogram carries.

SpectroBench closes both leaks. Its images carry no waveform. Its options are built so that none sits at the center. For real words, every ten questions share the same ten options, and each option is the right answer to exactly one of them. The option list is therefore identical whatever the answer is, and it cannot point to the answer. For made-up words, the four options cross two choices, the first sound \emph{m} or \emph{n} and the vowel \emph{ah} or \emph{oo}, giving \emph{mahv}, \emph{nahv}, \emph{moov} and \emph{noov}. Each option is one sound away from two others and two sounds away from the fourth, so no option is closer to the rest than any other. Finally, we ask every real-word, made-up-word and chord question again without the picture, to check that a model cannot answer from the options alone.

\subsection{Evaluating Draw Tasks}\label{sec:3.4}

In a Draw task, a model writes one Python function that returns the spectrogram as a table of numbers. The table has 513 rows, one for each pitch from 0 to 8000 Hz, and one column for every 8 milliseconds of time. Each number says how loud that pitch is at that moment. To draw a vowel, for example, the model raises the values along a few rows for the length of the vowel, and to draw an \emph{s} it fills the top rows with noise. The function may use only numpy and math, and an automatic check rejects audio libraries and Fourier transforms, so the model cannot synthesize a sound and convert it. It must place every band and line itself.

We turn each drawing into audio with a standard algorithm \citep{griffin1984} and score it by what can be heard. This conversion loses little. Real recordings turned into a spectrogram and back in the same way are still recognized, 99 of 100 words by Whisper and 90 by wav2vec 2.0, so when a drawing fails, the drawing itself is usually at fault rather than the conversion. For speech, two speech recognizers transcribe the audio into text, and we check whether the text is the requested word or phrase. A drawn word counts as correct when the transcript is exactly that word. For a drawn phrase, we count how many of the requested words appear in the transcript, and Appendix~\ref{app:A} (Table~\ref{tab:A2}) also reports the word error rate. For a melody, we measure the pitch of each drawn note and count it as in tune when it is within half a semitone of the target, a semitone being the step between neighboring piano keys.

We use two recognizers because no single one is a fair judge. Whisper \citep{radford2023} is trained to produce fluent text, so it tends to turn an unclear sound into a common word, which could reward a poor drawing by luck. Wav2vec 2.0 \citep{baevski2020} writes down the sounds it hears letter by letter, so it rarely produces a correct word by luck, but it misspells words that a person would understand, writing \emph{dina sar} for a drawn \emph{dinosaur}, for example. Because they err in opposite directions, we report both, together with the words that both get right. We also check whether a recognizer would report the target word for a drawing that is wrong. For this check we use the drawings of the first 15 target words in our list, all one-syllable words such as \emph{cat}, \emph{fish} and \emph{moon}. Each of the six models drew these words, and 79 of their drawings could be run. As drawn, Whisper hears 27 of these 79 correctly and wav2vec 2.0 hears 28. We then shuffle the rows of each drawing up and down, which keeps every mark on the canvas but scrambles the pitch, and play the result to the recognizers. Now neither reports a single target word, 0 of 79 for both, and Whisper mostly writes nothing or a stock phrase such as \emph{Thanks for watching}. The same drawings score only while their pitch pattern is intact, so the recognizers respond to what the model drew and do not produce target words on their own.

\subsection{Evaluated Models}\label{sec:3.5}

We test GPT-6.2 Astra, Claude Opus 5.5, Gemini 4 Neon, Gemini 4 Carbon, MiniMax-M3 and DeepSeek-V4 Vision, with 825 calls per model. These are the 600 prompts of the 500 items, because each real word is asked twice, once with options and once without, which adds 100 prompts, plus the 225 option questions asked again without the picture. No model receives audio. Percentages carry 95\% Wilson intervals \citep{wilson1927}, and paired comparisons use exact McNemar tests.

\section{Results on Read Tasks}\label{sec:4}

\begin{figure}[t]
\centering
\includegraphics[width=\linewidth]{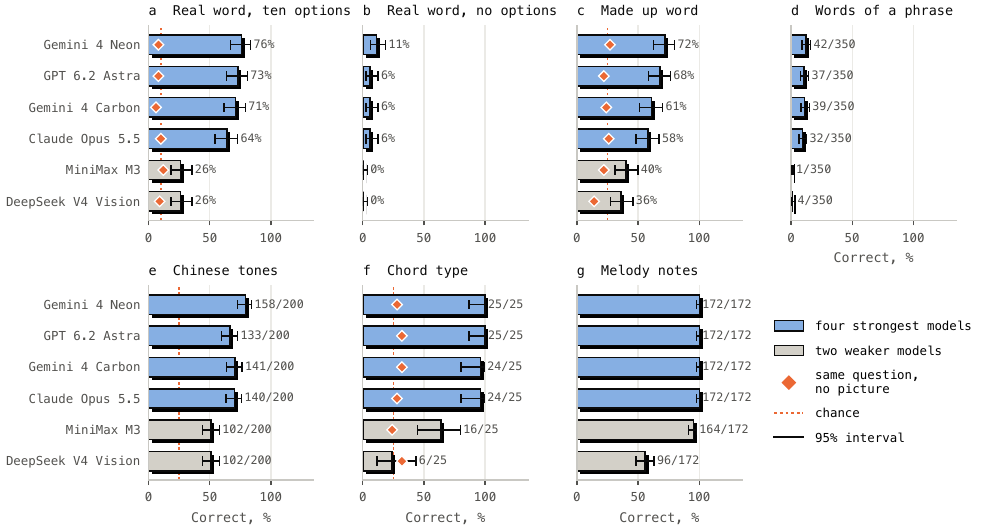}
\caption{Reading results. Orange diamonds show the same question asked without the picture. In \textbf{d}, a word counts if it appears anywhere in the answer. Whole phrases read exactly right, which are not drawn, are 1 of 100 for Gemini 4 Neon, GPT-6.2 Astra and Gemini 4 Carbon and 0 of 100 for the other three models.}
\label{fig:4}
\end{figure}

\textbf{Multiple-choice reading.} The four strongest models pick the right word among ten in 64\% to 76\% of cases (Figure~\ref{fig:4}a). Without the picture they fall to 6\% to 10\%, so the picture does the work. On made-up words, which are almost never real words, they reach 58\% to 72\% where chance is 25\%. MiniMax-M3 and DeepSeek-V4 Vision are much weaker but still above their no-picture scores. Differences among the four strongest are mostly too small to rank.

\textbf{Open-ended reading.} The same four models name 6 to 11 of the 100 words outright (Figure~\ref{fig:4}b). This is low but far from luck. To check this, we keep each model's 100 answers but pair them with the pictures in a random order. A model that guessed common words without looking would score just as well after this shuffle. For example, Gemini 4 Neon answered \emph{architecture} for the picture of \emph{architecture}, and paired with any other picture that answer would be wrong. After shuffling, each model's answers match only about 0.1 pictures on average, far below 6 to 11, so the correct answers come from the pictures. The hits include long words such as \emph{architecture}, \emph{associate} and \emph{unpublished}, and some misses come close (Table~\ref{tab:2}). The benchmark of \citet{loakman2025} used other words, tested open models of 7 to 38 billion parameters and always gave four options, and every model stayed near the 25\% chance level, with or without fine-tuning. The contrast with our results shows how quickly the best available VLMs have moved.

\begin{table}[t]
\centering
\caption{Selected answers with no options given. Many misses share sounds with the spoken word. The last row shows that others do not.}
\label{tab:2}
\small
\begin{tabularx}{\linewidth}{@{}l>{\hsize=0.939\hsize\centering\arraybackslash}X>{\hsize=0.939\hsize\centering\arraybackslash}X>{\hsize=1.061\hsize\centering\arraybackslash}X>{\hsize=1.061\hsize\centering\arraybackslash}X@{}}
\toprule
\textbf{Spoken word} & \textbf{GPT-6.2 Astra} & \textbf{Gemini 4 Neon} & \textbf{Claude Opus 5.5} & \textbf{Gemini 4 Carbon} \\
\midrule
unpublished & accomplished & unpunished & \textbf{unpublished} & unpunished \\
reflect & respect & respect & expect & insect \\
paddock & planet & jacket & jacket & jacket \\
swinging & swim & swimming & season & spin \\
plant & judge & cat & hot & test \\
\bottomrule
\end{tabularx}
\end{table}

\textbf{Phrase reading.} No model reads more than 1 of 100 phrases completely. The four strongest recover 32 to 42 of the 350 words, about one in ten. If we pair each answer with a randomly chosen other phrase, only about 3 words still match, so these hits too come from the pictures rather than from guessing. Phrases are much harder than single words because a word spoken alone is marked off by silence at its start and end. In a phrase the words run together without gaps, so a model must also work out where one word ends and the next begins.

\textbf{Tones and music.} The four strongest models label 67\% to 79\% of Chinese tones, name at least 24 of 25 chord types and read every note of every melody. Clean, regular lines are easy. The messy texture of speech is hard.

\textbf{Explanations and correctness.} We asked models to explain what they saw. When no options are given, all 29 correct answers of the four strongest models cite a specific time and frequency. So do 365 of their 369 wrong answers. The same holds for phrases in three of the four strongest models. The wrong phrase answers of Gemini 4 Neon, Claude Opus 5.5 and Gemini 4 Carbon cite a specific time and frequency in 98 of 99, 98 of 100 and 98 of 99 cases, while GPT-6.2 Astra does so in only 6 of 99. For \emph{paddock}, Claude Opus 5.5 places a vowel band at 700 Hz, a silence from 0.39 to 0.45 seconds and a final burst, and then concludes \emph{jacket}. A precise explanation of an image therefore does not tell a user whether the model read it correctly.

\section{Results on Draw Tasks}\label{sec:5}

\begin{figure}[t]
\centering
\includegraphics[width=\linewidth]{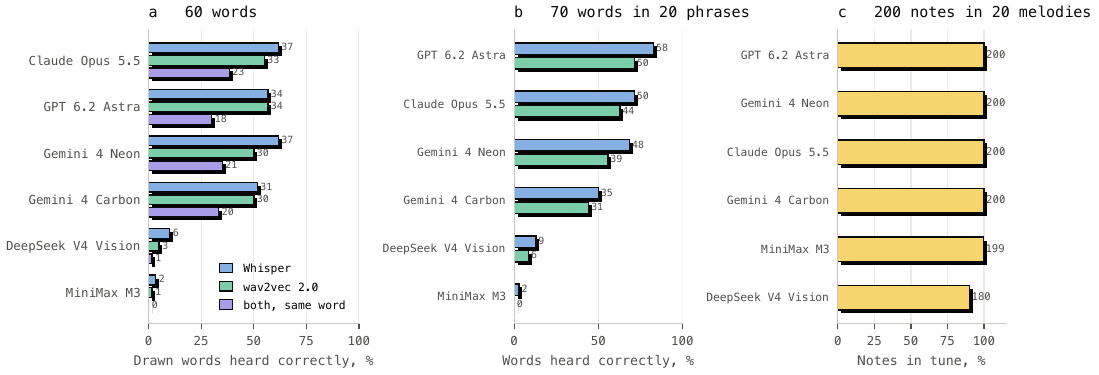}
\caption{Drawing results. Numbers next to the bars are counts. In \textbf{a}, purple counts the words that both speech recognizers transcribe as exactly the requested word.}
\label{fig:5}
\end{figure}

\textbf{Words.} Whisper hears 52\% to 62\% of the single words drawn by the four strongest models correctly, meaning that its transcript is exactly the requested word, and wav2vec 2.0 hears 50\% to 57\% correctly (Figure~\ref{fig:5}a). Both recognizers hear the same word correctly for 30\% to 38\% of the words. The two recognizers often disagree on drawings that are close but not perfect, because they handle unclear sounds in different ways. For example, for \emph{fish} drawn by GPT-6.2 Astra, wav2vec 2.0 writes \emph{fish} but Whisper writes \emph{sish}, and for \emph{dinosaur} drawn by Claude Opus 5.5, Whisper writes \emph{dinosaur} but wav2vec 2.0 writes \emph{dina sar}. No VLM saw or heard its own drawing, and none could try again.

\begin{figure}[t]
\centering
\includegraphics[width=\linewidth]{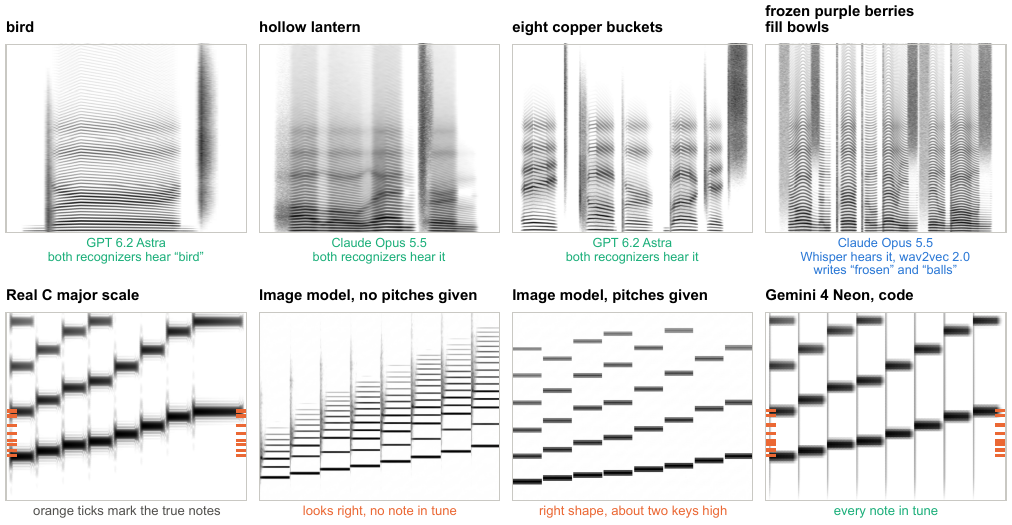}
\caption{Top, spectrograms drawn by VLMs, exactly as their code returned them. The text below each one says whether the speech recognizers heard the target after playback. Green means both did, and blue means only Whisper did. Bottom, a C major scale as a real recording, as drawn by Nano Banana 2, a text-to-image model, without and with the pitch of each note in the prompt, and as drawn by a VLM with code.}
\label{fig:6}
\end{figure}

\textbf{Phrases.} GPT-6.2 Astra is strongest. Whisper hears 58 of the 70 words in its 20 phrases and wav2vec 2.0 hears 50 (Figure~\ref{fig:5}b). Claude Opus 5.5 even draws the five-word phrase \emph{frozen purple berries fill bowls} well enough for Whisper to transcribe it exactly (Figure~\ref{fig:6}). \textbf{Melodies.} The four strongest models draw all 200 notes in tune.

\textbf{Comparison with a text-to-image model.} In a small pilot we also asked a text-to-image model, Nano Banana 2, which outputs a picture directly instead of writing code, to draw two melodies, a rising C major scale and a short familiar tune. Figure~\ref{fig:6} shows the scale. In the first prompt we asked only for a spectrogram of the melody. In the second we also listed the pitch of each note in hertz, for example 262 Hz for the first C. With the first prompt, no note of either melody is in tune. Real notes get farther apart as they rise, and the model spaces them almost evenly. With the pitches listed, the shape becomes right but the whole scale sits about two piano keys too high, and still no note of either melody is in tune. Gemini 4 Neon, writing code without any pitch given, gets the same scale right because it computes the position of each note itself. The text-to-image model can thus produce a picture that looks plausible but does not follow the rules described in the prompt.

\section{Comparison of Read and Draw}\label{sec:6}

\begin{figure}[t]
\centering
\includegraphics[width=\linewidth]{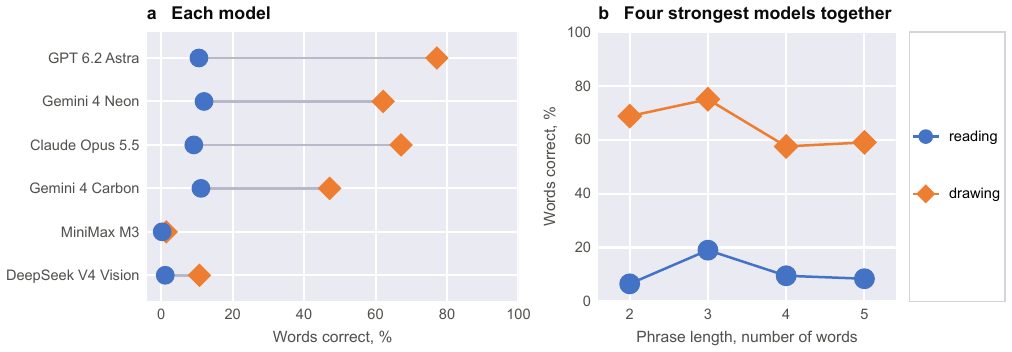}
\caption{Reading and drawing phrases of two to five words. Here, for reading, a word counts as correct if it appears in the answer of the model. For drawing, a word counts as correct if it appears in the transcript of the speech recognizer. Drawing scores average the two recognizers.}
\label{fig:7}
\end{figure}

Understanding is usually thought to be easier than generation. Here we see the reverse. When the four strongest models read a phrase, 9\% to 12\% of the words are correct. When they draw one, 47\% to 77\% are (Figure~\ref{fig:7}). The gap holds at every phrase length. Single words show the same pattern. With no options, these models name 6\% to 11\% of spoken words, while Whisper hears 52\% to 62\% of the words they draw correctly. Melodies are the exception, since both abilities are already perfect there.

We see two likely reasons. Drawing can start from knowledge. A model that knows how a word is pronounced can place one clean version of each sound, while a reader must cope with whatever the voice produced. The judges also differ. A drawing is judged by a speech recognizer trained on huge amounts of speech, which tolerates small errors, while a reading is judged against a single, strict correct answer. The comparison thus shows what current VLMs can be used for, not that drawing is easier in principle. Models that read well also tend to draw well.

\section{Case Study on Song Composition}\label{sec:7}

Can drawing scale up to a full song? As a case study outside the benchmark, we give Gemini 4 Neon, the composer, a written plan for each of three original 12-second songs, a synth ballad, a folk waltz and a blues groove. Each plan fixes the key, the tempo, the lyrics and when each line is sung, the notes of the melody, the chords and the instruments, which are a lead voice, bass, chords and drums. It also asks the composer to turn the accompaniment down by about 12 dB in the vocal range while the voice sings, so that the lyrics stay clear. The composer draws each song under the same code rules as the Draw tasks, and the drawing is turned into audio as before.

The composer first writes a draft with no feedback. Starting from this same draft, we run two separate revision branches of two rounds each. In every round the composer receives feedback on its latest version and rewrites its code. In the first branch the feedback comes from a metric critic, a set of programs that listen to the audio and report which lyric words Whisper heard, how far the sung notes are from the targets, and whether the key and tempo are right. In the second branch it comes from a visual critic, Claude Opus 5.5, which never hears the song. It sees only a spectrogram of the latest version and comments on what it sees, for example whether the vowel bands are sharp or whether the accompaniment covers the voice. Each song thus ends with three versions, the draft and the final version of each branch.

To compare the versions, we turn each one into a spectrogram, hide which version it is and show the three spectrograms of each song to two judge models, Claude Opus 5.5 and gpt-6.2-sol. The judges work separately, and each ranks the three versions of every song from best to worst. We add the second judge from another company because Claude Opus 5.5 is also the visual critic and might favor its own advice.

We also score every version with three measurements on its audio (Table~\ref{tab:3}). For the lyrics, Whisper transcribes the song and we count how many of the requested lyric words appear in the transcript. The three songs have 8, 8 and 9 lyric words, so the total is 25. For the key, a standard key-finding method measures how strongly each of the 12 notes of the octave sounds and compares this profile with the typical profile of every major and minor key \citep{krumhansl1990}. The closest key is the detected key, and a song counts as correct when it equals the requested key, so this count is out of 3 songs. For the tempo, the number of beats per minute, we find how often bursts of new sound such as drum hits repeat. The tempo error is the distance between this estimate and the requested tempo, averaged over the three songs. We call these three numbers the measured scores. The metric critic reports them to the composer, while the visual critic and the judges never see them.

\begin{table}[t]
\centering
\caption{Three English songs. Lyric words are counted over all three songs, which have 25 lyric words in total, and the key is counted per song. Tempo error is the distance between the measured and the requested beats per minute, averaged over the three songs. The last column counts how often a version was ranked best, out of 6 rankings, which are 3 songs ranked by each of 2 judges.}
\label{tab:3}
\small
\begin{tabularx}{\linewidth}{@{}l>{\hsize=1.118\hsize\centering\arraybackslash}X>{\hsize=0.772\hsize\centering\arraybackslash}X>{\hsize=1.338\hsize\centering\arraybackslash}X>{\hsize=0.772\hsize\centering\arraybackslash}X@{}}
\toprule
\textbf{Version} & \textbf{Lyric words heard} & \textbf{Key correct} & \textbf{Tempo error} & \textbf{Ranked best} \\
\midrule
First draft & 20 of 25 & 2 of 3 & 23.0 beats per minute & 0 of 6 \\
After visual critic & 24 of 25 & 3 of 3 & 61.4 beats per minute & \textbf{6 of 6} \\
After metric critic & \textbf{25 of 25} & 3 of 3 & \textbf{0.7 beats per minute} & 0 of 6 \\
\bottomrule
\end{tabularx}
\end{table}

\begin{figure}[t]
\centering
\includegraphics[width=\linewidth]{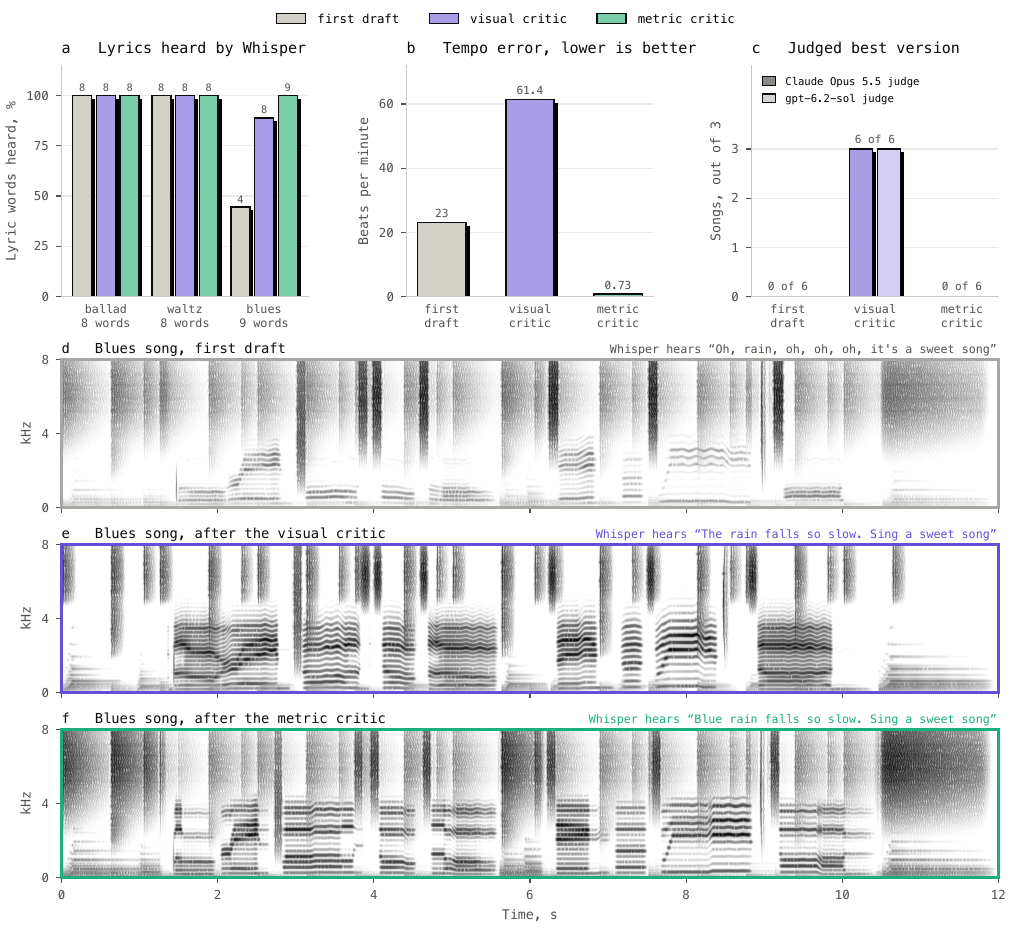}
\caption{Songs drawn by a VLM. Gray marks the first draft, violet the version after the visual critic and green the version after the metric critic. \textbf{a}, Lyric words Whisper heard in each song, with the count above each bar. \textbf{b}, Tempo error, the distance between the measured and the requested beats per minute, averaged over the three songs. \textbf{c}, How often each version was ranked best, with the darker bar for the Claude Opus 5.5 judge and the lighter bar for the gpt-6.2-sol judge. \textbf{d} to \textbf{f}, The blues song as first drafted and after each critic, with what Whisper heard. The vertical stripes in \textbf{f} are hard drum strokes that cross the voice.}
\label{fig:8}
\end{figure}

Both critics help (Table~\ref{tab:3}, Figure~\ref{fig:8}). From the picture alone, the visual critic saw that cymbal noise was covering the voice in the blues song, and after its advice Whisper understood 8 of 9 lyric words, up from 4. Yet the two critics lead to different songs. The metric critic helps the composer reach perfect lyrics and a steady beat, but by drawing hard drum stripes and stiff notes, and no judge ranks its songs first. The visual critic favors smooth singing and wins every ranking, while the beat drifts. The two ways of evaluating therefore disagree. The VLM judges, Claude Opus 5.5 and gpt-6.2-sol, prefer the songs from the visual critic, while the measured scores, namely lyric words heard, key and tempo error, favor the songs from the metric critic. A VLM judge that looks at a spectrogram may thus reward how a song looks rather than how it sounds. We therefore report the rankings of the VLM judges together with the measured scores (Table~\ref{tab:3}). One caveat is that these two VLM judges, like the visual critic, see only spectrograms, and Claude Opus 5.5 is itself the visual critic. Yet gpt-6.2-sol, which only ranked the versions and never took part in revising the songs, also ranked the version from the visual critic first for all three songs. Chinese songs work as well (Appendix~\ref{app:F}).

\section{Conclusion and Limitations}\label{sec:8}

We introduced SpectroBench to ask whether VLMs can read and draw voice. Current VLMs can read audio from spectrograms. With options they pick spoken words far above chance, without options they already name some words, and they read tones, chords and melodies almost perfectly. Whole phrases remain almost out of reach, even though for three of the four strongest models a wrong phrase answer comes with an explanation as detailed as a right word answer. Current VLMs can also draw audio, and they draw it more reliably than they read it. Their drawn words and phrases are often understood by speech recognizers and their drawn melodies are in tune. In a case study, a VLM composer can draw complete songs. Our study has two main limitations. The four strongest models already reach the ceiling on the melody items of our SpectroBench, so these items no longer separate them, and the song and image-generator studies are small.

\clearpage
\beginappendix
\renewcommand{\thetable}{\thesection\arabic{table}}
\counterwithin*{table}{section}

\section{Full Benchmark Results}\label{app:A}

This appendix lists every score behind Figures~\ref{fig:4} and~\ref{fig:5}. Each percentage is followed, in small gray type, by its 95\% Wilson interval.

\begin{table}[!htb]
\centering
\caption{Reading. Each No picture column asks the same question again without the picture. Word error rate is the number of wrong, missing and extra words divided by the number of spoken words, so it can exceed 100\%. Phrases answered is the share of the 100 phrase items for which the model returned any answer, since a model that runs out of output tokens returns nothing. Seeing the picture beats not seeing it for every model on real and made-up words, with one-sided exact McNemar p below 0.007.}
\label{tab:A1}
\scriptsize
\begin{tabularx}{\linewidth}{@{}l>{\hsize=1.448\hsize\centering\arraybackslash}X>{\hsize=0.741\hsize\centering\arraybackslash}X>{\hsize=1.392\hsize\centering\arraybackslash}X>{\hsize=1.163\hsize\centering\arraybackslash}X>{\hsize=0.741\hsize\centering\arraybackslash}X>{\hsize=1.448\hsize\centering\arraybackslash}X>{\hsize=1.105\hsize\centering\arraybackslash}X>{\hsize=0.677\hsize\centering\arraybackslash}X>{\hsize=0.677\hsize\centering\arraybackslash}X>{\hsize=0.741\hsize\centering\arraybackslash}X>{\hsize=0.865\hsize\centering\arraybackslash}X@{}}
\toprule
\textbf{Model} & \textbf{Real word, ten options} & \textbf{No picture} & \textbf{Real word, no options} & \textbf{Made-up word} & \textbf{No picture} & \textbf{Phrase word error rate} & \textbf{Phrases answered} & \textbf{Tones} & \textbf{Chords} & \textbf{No picture} & \textbf{Melody notes} \\
\midrule
GPT-6.2 Astra & \makecell{73.0\%\\{\tiny\color{gray}63.6 to 80.7}} & 8.0\% & \makecell{6.0\%\\{\tiny\color{gray}2.8 to 12.5}} & \makecell{68.0\%\\{\tiny\color{gray}58.3 to 76.3}} & 22.0\% & 92.3\% & 100.0\% & 66.5\% & 100.0\% & 32.0\% & 100.0\% \\
Gemini 4 Neon & \makecell{76.0\%\\{\tiny\color{gray}66.8 to 83.3}} & 8.0\% & \makecell{11.0\%\\{\tiny\color{gray}6.2 to 18.6}} & \makecell{72.0\%\\{\tiny\color{gray}62.5 to 79.9}} & 27.0\% & 97.1\% & 100.0\% & 79.0\% & 100.0\% & 28.0\% & 100.0\% \\
Claude Opus 5.5 & \makecell{64.0\%\\{\tiny\color{gray}54.2 to 72.7}} & 10.0\% & \makecell{6.0\%\\{\tiny\color{gray}2.8 to 12.5}} & \makecell{58.0\%\\{\tiny\color{gray}48.2 to 67.2}} & 26.0\% & 95.1\% & 100.0\% & 70.0\% & 96.0\% & 28.0\% & 100.0\% \\
Gemini 4 Carbon & \makecell{71.0\%\\{\tiny\color{gray}61.5 to 79.0}} & 6.0\% & \makecell{6.0\%\\{\tiny\color{gray}2.8 to 12.5}} & \makecell{61.0\%\\{\tiny\color{gray}51.2 to 70.0}} & 24.0\% & 98.6\% & 100.0\% & 70.5\% & 96.0\% & 32.0\% & 100.0\% \\
MiniMax-M3 & \makecell{26.0\%\\{\tiny\color{gray}18.4 to 35.4}} & 12.0\% & \makecell{0.0\%\\{\tiny\color{gray}0.0 to 3.7}} & \makecell{40.0\%\\{\tiny\color{gray}30.9 to 49.8}} & 22.0\% & 105.1\% & 38.0\% & 51.0\% & 64.0\% & 24.0\% & 95.3\% \\
DeepSeek-V4 Vision & \makecell{26.0\%\\{\tiny\color{gray}18.4 to 35.4}} & 9.0\% & \makecell{0.0\%\\{\tiny\color{gray}0.0 to 3.7}} & \makecell{36.0\%\\{\tiny\color{gray}27.3 to 45.8}} & 14.0\% & 111.7\% & 54.0\% & 51.0\% & 24.0\% & 32.0\% & 55.8\% \\
\bottomrule
\end{tabularx}
\end{table}

\begin{table}[!htb]
\centering
\caption{Drawing. The code check passes code that uses no audio library and no Fourier transform (Section~\ref{sec:3.4}), and Runs counts code that ran without error. A drawing that fails either check scores zero. Word columns give the share of the 60 drawn words transcribed exactly as the target, phrase columns cover the 70 words of the 20 drawn phrases, and notes in tune are within half a semitone of the target, out of 200. The last three rows are controls. The first turns real recordings into spectrograms and back, which shows the best score the conversion allows. The second shuffles the rows of each drawing as in Section~\ref{sec:3.4}, and the third scores each drawing against a different target. A dot marks a cell that does not apply. For real phrases, Whisper got stuck repeating one sentence. The 1.1\% caps the error of that sentence, and without the cap the figure is 22.3\%.}
\label{tab:A2}
\scriptsize
\begin{tabularx}{\linewidth}{@{}l>{\hsize=0.900\hsize\centering\arraybackslash}X>{\hsize=0.524\hsize\centering\arraybackslash}X>{\hsize=0.900\hsize\centering\arraybackslash}X>{\hsize=0.900\hsize\centering\arraybackslash}X>{\hsize=0.900\hsize\centering\arraybackslash}X>{\hsize=1.499\hsize\centering\arraybackslash}X>{\hsize=1.662\hsize\centering\arraybackslash}X>{\hsize=0.716\hsize\centering\arraybackslash}X@{}}
\toprule
\textbf{Model} & \textbf{Passes code check} & \textbf{Runs} & \textbf{Word, Whisper} & \textbf{Word, wav2vec 2.0} & \textbf{Word, both} & \textbf{Phrase word error rate, Whisper} & \textbf{Phrase word error rate, wav2vec 2.0} & \textbf{Notes in tune} \\
\midrule
GPT-6.2 Astra & 100/100 & 98/100 & \makecell{56.7\%\\{\tiny\color{gray}44.1 to 68.4}} & \makecell{56.7\%\\{\tiny\color{gray}44.1 to 68.4}} & \makecell{30.0\%\\{\tiny\color{gray}19.9 to 42.5}} & 22.9\% & 30.0\% & 200/200 \\
Gemini 4 Neon & 100/100 & 98/100 & \makecell{61.7\%\\{\tiny\color{gray}49.0 to 72.9}} & \makecell{50.0\%\\{\tiny\color{gray}37.7 to 62.3}} & \makecell{35.0\%\\{\tiny\color{gray}24.2 to 47.6}} & 32.9\% & 51.4\% & 200/200 \\
Claude Opus 5.5 & 100/100 & 99/100 & \makecell{61.7\%\\{\tiny\color{gray}49.0 to 72.9}} & \makecell{55.0\%\\{\tiny\color{gray}42.5 to 66.9}} & \makecell{38.3\%\\{\tiny\color{gray}27.1 to 51.0}} & 31.4\% & 38.6\% & 200/200 \\
Gemini 4 Carbon & 100/100 & 99/100 & \makecell{51.7\%\\{\tiny\color{gray}39.3 to 63.8}} & \makecell{50.0\%\\{\tiny\color{gray}37.7 to 62.3}} & \makecell{33.3\%\\{\tiny\color{gray}22.7 to 45.9}} & 58.6\% & 60.0\% & 200/200 \\
MiniMax-M3 & 86/100 & 54/100 & \makecell{3.3\%\\{\tiny\color{gray}0.9 to 11.4}} & \makecell{1.7\%\\{\tiny\color{gray}0.3 to 8.9}} & \makecell{0.0\%\\{\tiny\color{gray}0.0 to 6.0}} & 97.1\% & 100.0\% & 199/200 \\
DeepSeek-V4 Vision & 94/100 & 90/100 & \makecell{10.0\%\\{\tiny\color{gray}4.7 to 20.2}} & \makecell{5.0\%\\{\tiny\color{gray}1.7 to 13.7}} & \makecell{1.7\%\\{\tiny\color{gray}0.3 to 8.9}} & 101.4\% & 94.3\% & 180/200 \\
Real audio, same conversion & · & · & 99/100 & 90/100 & 89/100 & 1.1\% & 7.1\% & 200/200 \\
Shuffled drawings & · & · & 0/79 & 0/79 & 0/79 & 122.9\% & 100.0\% & 4.2\% \\
Scored against another target & · & · & 0/320 & 0/320 & 0/320 & 114.3\% & 110.8\% & 6.2\% \\
\bottomrule
\end{tabularx}
\end{table}

\section{Access to the Gemini Models}\label{app:B}

This appendix explains why part of the Gemini results came through a relay, a third-party service that forwards requests to a model, and how this may affect the Gemini scores in the main text. Part of the Gemini run first returned answers with no thinking and much lower scores. We discarded 112 answers of Gemini 4 Neon and 105 of Gemini 4 Carbon and finished the run through a relay. The relay supplied 259 of 500 picture answers and 63 of 100 drawings for Neon, and 436 of 500 and all 100 for Carbon. It reports no thinking tokens, the hidden reasoning a model writes before answering, and we cannot confirm its settings or the model behind it. We later repeated part of the run through the native interface. On the 55 ten-option questions that the relay had answered for Neon, the native model got 53 right and the relay 40, with 13 items better and none worse, exact McNemar p = 0.0002. Over the 81 ten-option questions with a native answer, Neon scores 93\%. For Carbon only 20 questions can be compared, 17 right against 14. The Gemini scores in the main text may therefore understate these two models. The main tables keep the complete run and will be updated once the native run is finished.

\section{Two Answer Leaks in Earlier Designs}\label{app:C}

Section~\ref{sec:3.3} describes two ways in which earlier question designs leak the answer. The two pilots below measure both leaks and motivate the design of SpectroBench.

\begin{table}[!htb]
\centering
\caption{The leak through the options. Each condition has 10 questions. Wrong picture shows the spectrogram of another question. When the wrong options are one sound away from the answer, models do as well without the picture as with it. Counts below 10 leave out calls that returned no answer.}
\label{tab:C1}
\small
\begin{tabularx}{\linewidth}{@{}l>{\hsize=1.025\hsize\centering\arraybackslash}X>{\hsize=0.878\hsize\centering\arraybackslash}X>{\hsize=1.097\hsize\centering\arraybackslash}X@{}}
\toprule
\textbf{Pilot, four options} & \textbf{Real picture} & \textbf{No picture} & \textbf{Wrong picture} \\
\midrule
Claude Opus 5.5, options that differ clearly & 10/10 & 4/10 & 2/10 \\
Gemini 4 Carbon, options that differ clearly & 10/10 & 1/10 & 1/7 \\
Claude Opus 5.5, options one sound apart & 6/10 & \textbf{7/10} & 3/10 \\
Gemini 4 Carbon, options one sound apart & 6/8 & \textbf{8/10} & 2/6 \\
\bottomrule
\end{tabularx}
\end{table}

\begin{table}[!htb]
\centering
\caption{The leak through the waveform. Each of the 30 questions asks which of four synthetic spoken words was said, with options of equal syllable count and similar length, using the image settings of \citet{loakman2025} on our own words. The waveform alone already gives 21 of 30, which is why SpectroBench shows only the spectrogram. These words are clearly spoken, so the scores are higher than in the benchmark.}
\label{tab:C2}
\small
\begin{tabularx}{\linewidth}{@{}l>{\hsize=1.000\hsize\centering\arraybackslash}X@{}}
\toprule
\textbf{What Claude Opus 5.5 sees} & \textbf{Correct} \\
\midrule
Options only & 8/30 \\
A bar marking only where the sound starts and ends & 10/30 \\
Waveform only & 21/30 \\
Spectrogram only & 29/30 \\
Waveform above spectrogram & 28/30 \\
\bottomrule
\end{tabularx}
\end{table}

An earlier pilot with no options used a dataset of only 35 common words, and Claude Opus 5.5 named 8 of 20. On the 100 varied words of SpectroBench it names 6 of 100. Small vocabularies make open-ended reading look much stronger than it is.

\section{Reasoning Effort and Picture Style}\label{app:D}

These pilots check whether reading depends on how long the model reasons or on how the picture is drawn. On 20 hard pilot items, each run three times, Claude Opus 5.5 scored 53.3\% at low and 61.7\% at high reasoning effort. Five items improved and none got worse, with sign test p = 0.0625. On 40 pilot items drawn in five styles, including other colors, a warped pitch axis and no axis labels, it scored 52.5\% to 60.0\%, with no significant difference. Neither setting changes the conclusions of the main text.

\section{Reading Drawings Made by Another VLM}\label{app:E}

A drawing can also be checked by another VLM instead of a speech recognizer. This pilot asks whether one VLM can read what another drew.

\begin{table}[!htb]
\centering
\caption{Each cell counts how many of six drawings the reader named correctly, with no options. A dot marks a pair we did not run, because no model reads its own drawings. Success depends strongly on the reader. These utterances are common, such as \emph{hello} and \emph{yes}, so they are easier than the benchmark words.}
\label{tab:E1}
\small
\begin{tabularx}{\linewidth}{@{}l>{\hsize=1.052\hsize\centering\arraybackslash}X>{\hsize=0.974\hsize\centering\arraybackslash}X>{\hsize=0.974\hsize\centering\arraybackslash}X@{}}
\toprule
\textbf{Drawn by} & \textbf{Read by Claude Opus 5.5} & \textbf{Read by GPT-6.2 Astra} & \textbf{Read by Gemini 4 Neon} \\
\midrule
GPT-6.2 Astra & 4/6 & · & 6/6 \\
Gemini 4 Neon & 5/6 & 2/6 & · \\
Claude Opus 5.5 & · & 0/6 & 5/6 \\
\bottomrule
\end{tabularx}
\end{table}

\section{Detailed Results for the Songs}\label{app:F}

This appendix gives the measurements behind Table~\ref{tab:3} for every version of every song, and a smaller study with three Chinese songs. Round 1 and round 2 are the two revisions of each branch, and the judges ranked only the first draft and the two final versions. Pitch error is the median distance between the sung notes and the target notes, measured with the pYIN pitch tracker \citep{mauch2014} in cents, where 100 cents is one piano key.

\begin{table}[!htb]
\centering
\caption{The written plans of the three English songs composed by Gemini 4 Neon.}
\label{tab:F1}
\small
\begin{tabularx}{\linewidth}{@{}l>{\hsize=1.811\hsize\centering\arraybackslash}X>{\hsize=0.518\hsize\centering\arraybackslash}X>{\hsize=0.597\hsize\centering\arraybackslash}X>{\hsize=1.075\hsize\centering\arraybackslash}X@{}}
\toprule
\textbf{Song} & \textbf{Lyrics} & \textbf{Lyric words} & \textbf{Requested key} & \textbf{Requested beats per minute} \\
\midrule
Synth ballad & \emph{Starlight shines so bright, stay with me tonight} & 8 & D minor & 100 \\
Folk waltz & \emph{Silver moon shines so free, lead me home} & 8 & G major & 90 \\
Blues groove & \emph{Blue rain falls so slow, sing a sweet song} & 9 & A minor & 96 \\
\bottomrule
\end{tabularx}
\end{table}

\begin{table}[!htb]
\centering
\caption{All 15 versions of the English songs. The two rank columns give the place each judge assigned, from 1 for best to 3 for worst, and a dot marks a version that was not ranked. In the folk waltz, the first draft and the second visual round add a backing voice a third above the melody, which raises the measured pitch error to about 200 cents, while the lead voice alone is off by only 5 cents.}
\label{tab:F2}
\scriptsize
\begin{tabularx}{\linewidth}{@{}l>{\hsize=1.031\hsize\centering\arraybackslash}X>{\hsize=1.965\hsize\centering\arraybackslash}X>{\hsize=0.828\hsize\centering\arraybackslash}X>{\hsize=0.702\hsize\centering\arraybackslash}X>{\hsize=0.786\hsize\centering\arraybackslash}X>{\hsize=0.869\hsize\centering\arraybackslash}X>{\hsize=0.991\hsize\centering\arraybackslash}X>{\hsize=0.828\hsize\centering\arraybackslash}X@{}}
\toprule
\textbf{Song} & \textbf{Version} & \textbf{What Whisper heard Whisper} & \textbf{Lyric words heard} & \textbf{Detected key} & \textbf{Beats per minute} & \textbf{Pitch error, cents} & \textbf{Rank, Claude Opus 5.5} & \textbf{Rank, gpt-6.2-sol} \\
\midrule
Synth ballad & First draft & \emph{Starlight shines so bright Stay with me tonight} & 8/8 & A minor, wrong & 64.7 & 0 & 2 & 2 \\
Synth ballad & Visual critic, round 1 & \emph{Starlight shines so bright Stay with me tonight} & 8/8 & D minor & 110.3 & 0 & · & · \\
Synth ballad & Visual critic, round 2 & \emph{Starlight shines so bright Stay with me tonight} & 8/8 & D minor & 163 & 2.5 & 1 & 1 \\
Synth ballad & Metric critic, round 1 & \emph{Starlight shines so bright Stay with me tonight} & 8/8 & D minor & 64.7 & 0 & · & · \\
Synth ballad & Metric critic, round 2 & \emph{Starlight shines so bright Stay with me tonight} & 8/8 & D minor & 98.7 & 0 & 3 & 3 \\
Folk waltz & First draft & \emph{Silver moon shines so free, lead me home.} & 8/8 & G major & 121 & 200 & 2 & 3 \\
Folk waltz & Visual critic, round 1 & \emph{Silver moon shines so free, lead me home.} & 8/8 & G major & 156.2 & 10 & · & · \\
Folk waltz & Visual critic, round 2 & \emph{Silver moon shines so free, lead me home.} & 8/8 & G major & 144.2 & 195 & 1 & 1 \\
Folk waltz & Metric critic, round 1 & \emph{Silver moon shines so free, lead me home.} & 8/8 & G major & 89.3 & 0 & · & · \\
Folk waltz & Metric critic, round 2 & \emph{Silver moon shines so free, lead me home.} & 8/8 & G major & 89.3 & 0 & 3 & 2 \\
Blues groove & First draft & \emph{Oh, rain, oh, oh, oh, it's a sweet song.} & 4/9 & A minor & 98.7 & 30 & 3 & 3 \\
Blues groove & Visual critic, round 1 & \emph{Our rain falls so slow Sing a sweet song} & 8/9 & A minor & 163 & 50 & · & · \\
Blues groove & Visual critic, round 2 & \emph{The rain falls so slow. Sing a sweet song.} & 8/9 & A minor & 163 & 20 & 1 & 1 \\
Blues groove & Metric critic, round 1 & \emph{The rain falls so slow. Sing a sweet song.} & 8/9 & A minor & 96.2 & 0 & · & · \\
Blues groove & Metric critic, round 2 & \emph{Blue rain falls so slow. Sing a sweet song.} & 9/9 & A minor & 96.2 & 0 & 2 & 2 \\
\bottomrule
\end{tabularx}
\end{table}

The Chinese songs follow the same procedure with Gemini 4 Neon as the composer and the metric critic only, and Whisper transcribes them in Chinese mode. Lyrics are scored by the share of the requested characters that appear in the transcript.

\begin{table}[!htb]
\centering
\caption{The written plans of the three Chinese songs.}
\label{tab:F3}
\small
\begin{tabularx}{\linewidth}{@{}l>{\hsize=1.334\hsize\centering\arraybackslash}X>{\hsize=0.592\hsize\centering\arraybackslash}X>{\hsize=0.740\hsize\centering\arraybackslash}X>{\hsize=1.334\hsize\centering\arraybackslash}X@{}}
\toprule
\textbf{Song} & \textbf{Lyrics} & \textbf{Characters} & \textbf{Requested key} & \textbf{Requested beats per minute} \\
\midrule
Pentatonic folk & \zh{明月照山川，清风入梦来} & 10 & D major & 84 \\
Piano pop & \zh{星光照亮黑夜，我在等你回来} & 12 & C major & 88 \\
City pop & \zh{小雨慢慢落下，城市灯火闪烁} & 12 & A minor & 96 \\
\bottomrule
\end{tabularx}
\end{table}

\begin{table}[!htb]
\centering
\caption{All 9 versions of the Chinese songs. For two first drafts Whisper wrote a stock sentence from online video captions that asks viewers to like and subscribe, which it tends to produce when it cannot make out any words, so no character counts. In the piano pop song the only miss turns \zh{星} into \zh{心}, which differ only in their final nasal sound, and in the city pop song the only miss in round 2 turns \zh{火} into \zh{花}, which differ in one vowel. In the pentatonic folk song most notes of the first draft are measured an octave too low, which gives 1200 cents, and round 1 fixes the octave while losing some characters.}
\label{tab:F4}
\scriptsize
\begin{tabularx}{\linewidth}{@{}l>{\hsize=0.629\hsize\centering\arraybackslash}X>{\hsize=2.005\hsize\centering\arraybackslash}X>{\hsize=0.865\hsize\centering\arraybackslash}X>{\hsize=0.678\hsize\centering\arraybackslash}X>{\hsize=0.865\hsize\centering\arraybackslash}X>{\hsize=0.957\hsize\centering\arraybackslash}X@{}}
\toprule
\textbf{Song} & \textbf{Version} & \textbf{What Whisper heard Whisper} & \textbf{Characters heard} & \textbf{Detected key} & \textbf{Beats per minute} & \textbf{Pitch error, cents} \\
\midrule
Pentatonic folk & First draft & \zh{明月照山川},\zh{青春如梦来。} & 7/10 & D major & 83.3 & 1200 \\
Pentatonic folk & Round 1 & \zh{明月正生穿幸福如梦来} & 4/10 & D major & 83.3 & 0 \\
Pentatonic folk & Round 2 & \zh{明月照山川} \zh{青草入梦来} & 8/10 & D major & 83.3 & 0 \\
Piano pop & First draft & \zh{请不吝点赞} \zh{订阅} \zh{转发} \zh{打赏支持明镜与点点栏目} & 0/12 & C major & 87.2 & 0 \\
Piano pop & Round 1 & \zh{心光照亮黑夜我在等你回来} & 11/12 & C major & 89.3 & 0 \\
Piano pop & Round 2 & \zh{心光照亮黑夜我在等你回来} & 11/12 & C major & 87.2 & 0 \\
City pop & First draft & \zh{请不吝点赞} \zh{订阅} \zh{转发} \zh{打赏支持明镜与点点栏目} & 0/12 & A minor & 96.2 & 0 \\
City pop & Round 1 & \zh{小雨慢慢落下城市正复闪烁} & 10/12 & A minor & 96.2 & 0 \\
City pop & Round 2 & \zh{小雨慢慢落下城市灯花闪烁} & 11/12 & A minor & 96.2 & 0 \\
\bottomrule
\end{tabularx}
\end{table}

\section{Image Settings and Prompts}\label{app:G}

Speech images show 0 to 8 kHz. Because tones and music lie at low pitches, images of tones show only 0 to 1800 Hz and images of chords and melodies only 0 to 2000 Hz. Every recording kept for the real-word task was transcribed correctly by both recognizers. Of the 400 made-up options, 16 match a dictionary entry, such as \emph{toys}. The real-word prompt without options asks the model to analyze the sound segments briefly and then give the answer on a single line. The drawing prompt gives the target, the grid size and the rules of Section~\ref{sec:3.4}, and names the kinds of marks to paint, but no pitches for vowels. For melodies it gives only the reference note A4 at 440 Hz. All prompts, items, answers and code are released with the benchmark.

\end{document}